\documentclass[conference]{IEEEtran}
\IEEEoverridecommandlockouts
\usepackage{cite}
\usepackage{amsmath,amssymb,amsfonts}
\usepackage{algorithmic}
\usepackage{graphicx}
\usepackage{textcomp}
\usepackage{xcolor}
\usepackage{booktabs}
\usepackage{array}
\usepackage{algorithm}
\usepackage{url}
\makeatletter
\renewcommand{\footnoterule}{%
  \kern-3pt
  \hrule width \columnwidth height 0.4pt
  \kern2.6pt
}
\makeatother
\begin{document}

\title{Design and Evaluation of an On-Premises Verifiable AI Feedback System for Handwritten College English Writing%
\thanks{This work was supported by the Joint Funding Project for Foreign
Language Research of Hunan Provincial Social Science Foundation (Grant No.
25WLH21).}}

\author{\IEEEauthorblockN{Baorong Huang}
\IEEEauthorblockA{\textit{School of Foreign Languages and International Education} \\
\textit{Huaihua University}\\
Huaihua, China \\
huangbaorong2000@163.com}
}

\maketitle

\begin{abstract}
Generative artificial intelligence has undermined authorship assumptions in
digitally submitted essays, while commercial automated writing evaluation (AWE)
platforms raise concerns over fees, opaque scoring, and data privacy. This
paper presents an on-premises AI feedback system for handwritten College
English writing. Timed in-class essays are batch-scanned, transcribed verbatim
by a local vision-language model, and graded by a local large language model
against the College English Test (CET) rubric to produce bilingual error
annotations and targeted exercises. A three-tier quality-assurance pipeline of
code verification, roster checks, and teacher arbitration prevents unvalidated
outputs from reaching students. Across six batches in fall 2026 (808
submissions; 8,391 verified annotations), the system cut turnaround to the same day at near-zero marginal cost while intercepting
hallucinated quotes in 26.7\% of graded records (216/808) and resolving 262 of
808 pages via identity checks. A student survey ($N = 84$) showed positive user
experience (UEQ-S $+0.98$, $p < .001$) and high usefulness (63.1\%--76.2\%
top-two-box), while a modest SUS score (60.4) highlighted onboarding and
mobile-usability needs. The complete prompt templates and implementation
details are available on GitHub:
\url{https://github.com/BaorongHuang-AI/papergrad}.
\end{abstract}

\begin{IEEEkeywords}
automated writing evaluation, College English writing, generative AI, formative feedback
\end{IEEEkeywords}

\section{Introduction}
Formative writing instruction requires frequent practice and timely
diagnostic feedback \cite{b6}. In large College English classes
at Chinese universities, however, one instructor may assess over a hundred
essays per assignment. By the time feedback is returned, students may no longer remember
the choices they made while writing, making the feedback less useful for
revision. Although automated writing evaluation (AWE)
can shorten this loop \cite{b3}, current AWE systems have two major limitations. First, students may use LLMs to generate or revise digitally submitted essays, making
authorship difficult to verify and increasing concerns about academic
integrity and over-reliance on AI \cite{b8}, \cite{b19}. Second, commercial AWE platforms
may send student work to external servers, charge a fee for each essay, and
provide explanations not well targeted to the current levels of the students. Consequently,
instructors have limited control over student data and limited ability to
examine or override automated assessments \cite{b13, b19}.

To address these concerns, this paper presents an on-premises
``paper-to-feedback'' system combining timed, in-class handwriting for
authorship assurance, batch scanning, and local AI processing. Open-weight
models on a single consumer-grade workstation transcribe essays, grade them
against the CET rubric, annotate errors, and generate exercises without cloud
uploads and at near-zero marginal cost. A three-tier quality-assurance (QA)
pipeline, including code-based verification, roster-based identity checks, and teacher
arbitration, mitigates model errors and supports an auditable workflow.

Guided by recent empirical frameworks for AI-assisted education
\cite{b17,b18,b19}, this study investigates how local VLMs and LLMs can
be integrated with deterministic verification and teacher arbitration to
enable private and reliable grading of handwritten English essays. It
further evaluates the system's throughput, feedback granularity, and
guardrail intervention rates during a semester-long, course-scale deployment. Finally, it 
 examines learners' perceptions of the usability, user experience, and
pedagogical usefulness of the interactive feedback.

The remainder of this paper is organized as follows. Section~II reviews related work; Section~III describes the system architecture and QA mechanisms; Section~IV presents the deployment and survey methodology; Section~V reports and discusses the empirical results; and Section~VI concludes the paper.
\begin{figure*}[t]
\centerline{\includegraphics[width=0.96\textwidth]{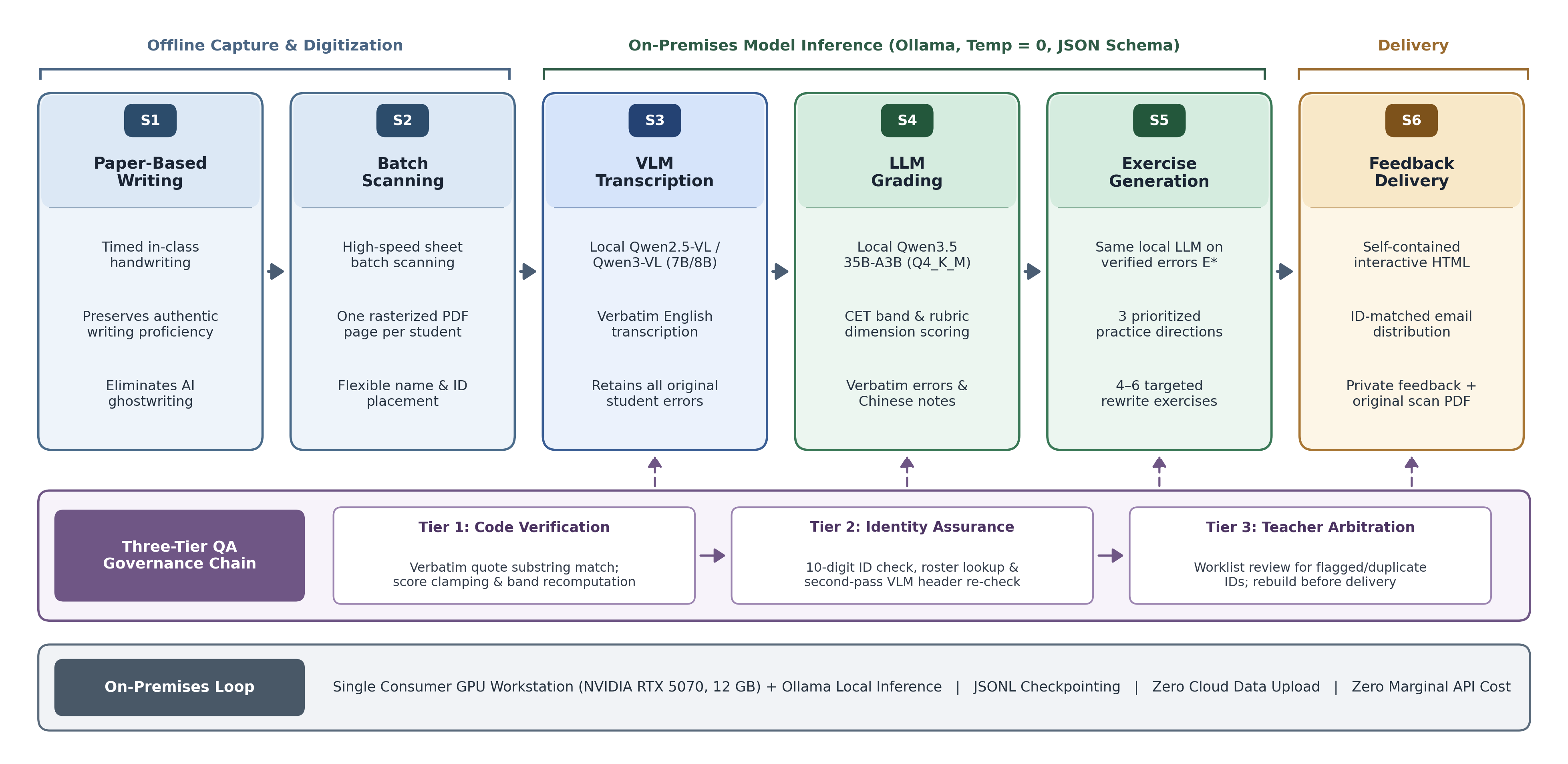}}
\caption{On-premises feedback pipeline: offline capture (S1--S2), local
VLM/LLM processing (S3--S5), and private delivery (S6), with three-tier
quality assurance on a single local GPU workstation.}
\label{fig1}
\end{figure*}
\section{Literature Review}

\subsection{Automated Writing Evaluation and Formative Feedback}

Automated essay scoring began with Project Essay Grade \cite{b1} and later
developed into feature-based systems such as e-rater \cite{b2} and other
automated writing evaluation (AWE) tools \cite{b3}. Their educational value,
however, depends not only on accurate scoring but also on whether the
feedback is timely, specific, and actionable \cite{b7}.
Studies of L2 writing further show that students engage productively with
automated feedback when it is integrated into a coherent pedagogical process
\cite{b4,b5}. Recent research demonstrates both the value and limitations of AI-assisted
writing feedback. Sari and Han \cite{b17} found that combining teacher and AWE
feedback significantly improved EFL undergraduates' writing self-efficacy and
performance, although students also reported redundant comments and
insufficient explanations. Huang \emph{et al.} \cite{b18} similarly showed that
specific feedback and structured opportunities to act on it improved revision
outcomes. Nevertheless, a systematic review by Abudalfa and Barrot \cite{b19}
identified concerns about accuracy, transparency, and academic
integrity in GenAI-powered AWE. These findings challenge two assumptions
underlying mainstream online platforms: that digitally submitted text
represents unaided student authorship, and that identifiable manuscripts can
be uploaded to external cloud services without compromising student privacy.
Generative AI has made both assumptions increasingly difficult to sustain.

\subsection{LLMs, Local Multimodal Models, and Learner Experience}

Large language models (LLMs) are increasingly deployed for formative writing
feedback \cite{b8}. In an EFL classroom study, Meyer \emph{et al.}
\cite{b20} showed that LLM-generated feedback significantly enhanced students'
text revision, task motivation, and positive emotions. However, Pack \emph{et al.} \cite{b21} identified substantial differences among four LLMs scoring ELL essays, as well as fluctuations over time, highlighting the need for rubric calibration and independent verification.
These findings indicate that LLM-generated scores and annotations require
independent validation rather than direct acceptance. Human oversight remains
essential, but reviewing every output is impractical in large classes. A more
scalable approach is to combine automated validation with selective teacher
review. Grammar-constrained decoding enforces schema-compliant JSON output, while verbatim quote grounding rejects error annotations whose quoted text cannot be located in the transcript. Together, these checks remove malformed or unsupported outputs, allowing teachers to focus on cases that require professional judgment.

Open-weight models further enable these safeguards to be implemented locally.
Qwen-VL models \cite{b10,b11} can recognize handwritten English essays and
non-Latin identity fields across answer sheets and transcribe them verbatim,
preserving assessment-relevant errors. Poli\v{c}ar \emph{et al.} \cite{b22}
found that locally hosted open-source LLMs matched commercial APIs in
automated assignment grading while preserving student privacy. Lin
\emph{et al.} \cite{b23} also emphasized their benefits for transparency,
institutional governance, and cost control, consistent with international AI
ethics guidance \cite{b13}. To evaluate the resulting student-facing feedback,
we combine the System Usability Scale (SUS) \cite{b14,b15}, the short User
Experience Questionnaire (UEQ-S) \cite{b16}, feature-usefulness ratings, and
open-ended responses, following mixed-instrument AWE evaluation practices
\cite{b5}.

\section{System Design and Implementation}

\subsection{Design and Pipeline Overview}
The proposed system incorporates four design properties: (1)~\emph{assessment
validity}, through supervised handwriting at capture (S1);
(2)~\emph{data sovereignty}, through campus-only scanning, inference, and
storage (S2--S6); (3)~\emph{teacher control}, through deterministic validation
and arbitration before delivery (S4--S6); and (4)~\emph{economic
sustainability}, through open-weight models running on a single consumer
workstation. Fig.~\ref{fig1} summarizes the resulting workflow.

\begin{enumerate}
\item \textbf{S1 Paper-Based Writing:} Students handwrite timed CET-4
essays or translations in class, establishing authorship through the
supervised setting rather than AI-detection software.
\item \textbf{S2 Batch Scanning:} A document scanner produces one class PDF,
whose pages are rasterized at $2\times$ zoom for vision-model input.
\item \textbf{S3 Local VLM Transcription:} The VLM returns a JSON record
containing the student's Chinese name, student ID, verbatim English
transcript, blank-page flag, and legibility notes.
\item \textbf{S4 Local LLM Grading:} The LLM applies the rubric and returns
ranked errors (category, verbatim quote, correction, and Chinese explanation),
dimension assessments, a raw score, and brief commentary.
\item \textbf{S5 Personalized Exercises:} Using only the code-verified error
list (Section~III-C), the LLM generates three practice priorities and 4--6
targeted exercises.
\item \textbf{S6 Report Delivery:} Verified errors are highlighted in a
self-contained interactive HTML report; an ID-matched mailer sends each
student only their report and original scanned PDF.
\end{enumerate}

Table~\ref{tab:config} summarizes the Ollama configuration. All calls use
temperature~0 and stage-specific JSON Schemas. The 4-bit 35B-A3B
mixture-of-experts LLM (approximately 3B active parameters) and 7B/8B VLM
share a 16~GB NVIDIA RTX~5070Ti through sequential model loading. The client
retries after 5/15/45~s and falls back to plain JSON when grammar constraints
are unsupported.

\begin{table}[htbp]
\caption{Local Model and Decoding Configuration}
\begin{center}
\footnotesize
\setlength{\tabcolsep}{4pt}
\begin{tabular}{@{}p{1.45cm}p{2.95cm}p{2.75cm}@{}}
\toprule
\textbf{Stage} & \textbf{Local Model (Ollama)} & \textbf{Decoding Settings} \\
\midrule
S3 Transcription & Qwen2.5-VL 7B (batches 2--4, 6); Qwen3-VL 8B (batches 1, 3, 5) & ctx 16,384; max 8,000 out; temp 0; JSON schema \\
S4 Grading & Qwen3.5 35B-A3B (Q4\_K\_M) & ctx 16,384; max 4,000 out; temp 0; JSON schema \\
S5 Exercises & Qwen3.5 35B-A3B (Q4\_K\_M) & Same as S4 \\
ID Re-Check & Qwen2.5-VL 7B / Qwen3-VL 8B & temp 0; JSON schema \\
\bottomrule
\end{tabular}
\label{tab:config}
\end{center}
\end{table}
\subsection{Domain-Specific Prompt Design}

Prompt design is central to system reliability because each stage poses a
different risk: the VLM may silently correct the errors that assessment is
intended to diagnose, the grading LLM may drift from the CET rubric, and the
exercise generator may introduce unsupported content. We therefore use
stage-specific prompts as explicit task specifications, complemented by
deterministic verification. S3 requires verbatim extraction of the final,
uncrossed-out text without correcting spelling, grammar, punctuation, or
capitalization. S4 first assigns one of five global-impression bands (13--15, 10--12,
7--9, 4--6, or 1--3), then adjusts the integer score ($\pm 1$) based on
content, language, and structure along with deductions for word count
($-1$ to $-9$), spelling ($-1$ per five errors, capped at $-3$), and heavy
template reliance (score capped at 8) in accordance with the official
CET-4 scoring rubric. S5 uses only verified errors and includes at least two rewrite items that quote the student's transcript verbatim. Table~\ref{tab:prompts} lists the key prompt clauses. The complete prompt templates and implementation details are available in the project repository:
\url{https://github.com/BaorongHuang-AI/papergrad}.

\begin{table}[htbp]
\caption{Key Prompt Constraints by Model Stage}
\begin{center}
\footnotesize
\setlength{\tabcolsep}{4pt}
\begin{tabular}{@{}p{0.7cm}p{6.8cm}@{}}
\toprule
\textbf{Stage} & \textbf{Core Prompt Constraints (Abridged)} \\
\midrule
S3 & ``Your job is EXTRACTION, not correction.'' ``Preserve every
misspelling\dots NEVER correct spelling, grammar, word choice, punctuation, or
capitalization.'' ``Search the ENTIRE page'' for name and 10-digit ID starting
with \texttt{26000}. \\
S4 & ``Only flag errors that ACTUALLY APPEAR in the transcript.''
``\emph{original} MUST be an exact quote copied character-for-character.'' ``Do
not flag the same span twice.'' Band-first procedure; ``avoid clustering every
essay in the middle band.'' \\
S5 & ``Never invent errors that are not in the provided error list or
transcript.'' Exactly 3 focus points citing \emph{this} student's errors; at
least 2 rewrite items quoting the transcript verbatim. \\
\bottomrule
\end{tabular}
\label{tab:prompts}
\end{center}
\end{table}

\subsection{Tier 1 QA: Verifiable Error Annotation and Score Checking}

Tier 1 checks every error annotation before adding it to a feedback report.
For matching, the code normalizes whitespace and letter case. An annotation is
accepted only if it uses an approved error category, contains all four required
fields, quotes a passage from the transcript, and does not repeat a previously
accepted quote. The code then locates the quoted passage in the original
transcript so that it can be highlighted accurately in the HTML report.

Scores are checked separately because JSON Schema can verify data types but
not valid scoring ranges. For CET tasks, the code limits scores to 0--15 and
assigns the corresponding official band. 

\subsection{Tiers 2--3 QA: Identity Assurance and Teacher Arbitration}
Tiers 2 and 3 verify student identity before email delivery. The system first
checks that each ID contains the specific format, that is, \texttt{26000} followed by five digits, flagging invalid IDs rather than guessing them. It then compares the extracted name and
ID with the official roster, treats roster names as authoritative, and logs OCR
conflicts as \texttt{id\_name\_mismatch}. If needed, the code attempts recovery
only when exactly one roster entry matches. A VLM rereads unresolved page headers,
while remaining conflicts and duplicate IDs are sent to the instructor. Every
flagged page is adjudicated, and corrected reports are regenerated before
delivery. Algorithm~\ref{alg:qa} summarizes this workflow. JSONL checkpoints
keyed by PDF and page number allow reruns to skip completed pages.

\begin{algorithm}[t]
\caption{Verified Processing With Three-Tier QA}
\label{alg:qa}
\footnotesize
\begin{algorithmic}[1]
\REQUIRE Scanned page image, enrollment roster, and JSON schemas
\STATE Transcribe name, student ID, and essay using the local VLM
\IF{ID is malformed or conflicts with the roster}
    \STATE Add the page to the teacher worklist and continue
\ENDIF
\STATE Grade the transcript using the local LLM
\STATE Verify error quotes, remove duplicates, and retain at most 15 errors
\STATE Clamp the score and recompute its band in code
\STATE Generate 3 focus points and 4--6 exercises from verified errors
\STATE Render the HTML report and write a JSONL checkpoint
\FORALL{flagged pages in the teacher worklist}
    \STATE Apply the teacher's ruling and rebuild the affected report
\ENDFOR
\STATE Send each student only their own HTML report and scanned PDF
\end{algorithmic}
\end{algorithm}

\section{Methodology}

\subsection{Context, Procedure, and Instruments}

The system was deployed during fall 2026 (September--December) in College
English courses taught by the author at a public university in Hunan Province, China.
Across six batches (writing practice, translation practice, and two CET-4 mock
tests), 808 handwritten submissions from four cohorts of first-year non-English
majors were processed. Each batch followed the same same-day workflow: timed
in-class handwriting, batch scanning, local VLM/LLM inference and verification,
teacher arbitration of flagged identity cases, and private email delivery of
the HTML report plus original scan. At the end of the semester, students who had used the HTML reports were invited to complete an anonymous online survey. A total of 84 valid responses were received, with a median completion time of 260~s. The evaluation combined these survey responses
with operational JSONL logs recording processing time at each stage, verified
error distributions, and quality-assurance flags.

The questionnaire included the 10-item SUS (5-point Chinese adaptation)
\cite{b14}, the 8-item UEQ-S (7-point bipolar scale) \cite{b16}, six
feature-usefulness items (F1--F6), and two effectiveness items (EFF1--EFF2)
rated on 5-point scales. Students also ranked their three most useful features
and answered five open-ended questions (Q1--Q5) about useful experiences,
moments of distrust, comparisons with previous feedback, attitudes toward local
processing, and suggested improvements.

\subsection{Data Analysis}

Quantitative analyses were conducted for closed-ended items, while open-ended
responses were analyzed qualitatively. Descriptive statistics were used to
summarize response patterns, and Cronbach's $\alpha$ was calculated to assess
the internal consistency of the multi-item scales. For the 5-point items,
top-two-box rates were computed as the proportion of ratings in the two highest
categories (4 or 5), providing a measure of favorable evaluations.

Standard scoring procedures were used to ensure interpretability and
comparability with established benchmarks. SUS items were converted to 0--4
contributions, with even-numbered items reverse-coded so that higher scores
consistently indicated better usability. The aggregate score was then linearly
transformed to the conventional 0--100 scale, which is not a percentage
\cite{b14}. UEQ-S ratings were rescaled from 1--7 to $-3$ to $+3$ to facilitate
interpretation relative to a neutral value of 0 \cite{b16}. One-sample
$t$-tests assessed whether the observed means differed significantly from
these neutral values and whether F1--F6 and EFF1--EFF2 ratings differed from
the scale midpoint of 3.0. Cohen's $d$ was reported to quantify effect
magnitude, complementing the statistical significance indicated by the
$t$-tests.

Open-ended responses were analyzed using inductive thematic coding, whereby
categories were derived from the data rather than specified a priori. Each
prompt had 62--64 substantive responses.

\section{Results and Discussion}

\subsection{Scale, Throughput, and Feedback Granularity}

The system processed 808 submissions, generated the
exercise sets, and sent the feedback emails. The models ran sequentially on a single NVIDIA RTX~5070Ti GPU.
Average processing times per page were 3--6~s for transcription, 18~s for
grading, and 15~s for exercise generation. A representative batch of 172 essays
was completed in approximately 105~minutes from scanning to report delivery.

The system inserted 8,391 code-verified error annotations into student reports,
averaging approximately 10 per submission. Each annotation included a correction
and a Chinese explanation. As shown in Table~\ref{tab1}, grammar was the most
common error category (59.5\%), followed by spelling (11.7\%) and word choice
(10.7\%). 
CET-rubric scores summarized performance on individual tasks. The November task
($n = 161$) yielded a mean score of $5.81/15$, with 62.7\% of submissions in
the 4--6 band. The December mock tests yielded mean scores of 6.08 ($n = 96$)
and 6.25 ($n = 157$), suggesting improvement over time.

\begin{table}[htbp]
\caption{Distribution of Code-Verified Error Annotations ($N = 8,391$)}
\begin{center}
\footnotesize
\begin{tabular}{@{}lrr@{}}
\toprule
\textbf{Error Category} & \textbf{Count} & \textbf{Share (\%)} \\
\midrule
Grammar & 4,993 & 59.5 \\
Spelling & 981 & 11.7 \\
Word choice & 896 & 10.7 \\
Punctuation & 470 & 5.6 \\
Mistranslation (translation tasks) & 458 & 5.5 \\
Fluency & 316 & 3.8 \\
Capitalization & 235 & 2.8 \\
Omission (translation tasks) & 42 & 0.5 \\
\midrule
\textbf{Total} & \textbf{8,391} & \textbf{100.0} \\
\bottomrule
\multicolumn{1}{@{}l}{\scriptsize Note: Percentages may not sum to 100.0\% due to rounding.}
\end{tabular}
\label{tab1}
\end{center}
\end{table}

\subsection{Guardrail Intervention Rates}

Table~\ref{tab:guard} summarizes the QA interventions. Exact substring
verification discarded at least one hallucinated or mismatched quote in 216 of
808 graded records (26.7\%). Among 808 scanned pages, roster matching resolved
242 identity cases, while the instructor reviewed 20 additional pages with
malformed IDs, missing fields, or duplicates before delivery. No misdirected
emails occurred during the semester.

\begin{table}[htbp]
\caption{Logged Guardrail Interventions Across Six Batches}
\begin{center}
\footnotesize
\begin{tabular}{@{}lrl@{}}
\toprule
\textbf{Verification Check} & \textbf{Count} & \textbf{Base} \\
\midrule
Dropped hallucinated/mismatched quotes & 216 & 808 graded \\
Error list truncated at cap (15 items) & 10 & 808 graded \\
Score or sentence-count corrections & 6 & 808 graded \\
IDs resolved via roster matching & 242 & 808 pages \\
ID format failures (invalid 10-digit ID) & 9 & 808 pages \\
Missing ID / missing name & 7 / 6 & 808 pages \\
Duplicate IDs (two pages, one ID) & 4 & 808 pages \\
\bottomrule
\multicolumn{3}{@{}l}{\scriptsize Note: Pages could trigger multiple flags (20 unique pages reviewed).}
\end{tabular}
\label{tab:guard}
\end{center}
\end{table}

\subsection{Usability, User Experience, and Feature Usefulness}

Student evaluations indicated positive user experience alongside initial
learnability difficulties. SUS showed good internal consistency
($\alpha = 0.813$), with a mean of 60.39 ($\mathrm{SD} = 13.64$, median
57.50), below the benchmark of 68 \cite{b15}. Adjusted item scores were highest
for feature integration (2.88) and frequent-use intention (2.83), but lower for
reversed complexity (1.92), pre-learning demand (2.06), and support need
(2.21), indicating difficulties when first learning the system. UEQ-S also showed good internal consistency ($\alpha = 0.928$), with all eight items  above the neutral midpoint ($p < .001$;
see Table~\ref{tab2}). The highest ratings concerned leading-edge design ($+1.27$),
clarity ($+1.17$), and supportiveness ($+1.05$), while ease of use received the
lowest, though still positive ($+0.71$). Pragmatic
($+0.99 \pm 1.07$, $d = 0.92$) and hedonic ($+0.97 \pm 1.08$, $d = 0.90$)
quality were both rated ``above average,'' with an overall score of
$+0.98 \pm 0.99$ ($d = 0.98$). These results suggest that students valued the
system's clarity, supportiveness, and innovativeness during use, despite
initial difficulties.

\begin{table}[htbp]
\caption{UEQ-S Item and Dimension Statistics ($N = 84$; Scale $-3$ to $+3$)}
\begin{center}
\footnotesize
\setlength{\tabcolsep}{4pt}
\begin{tabular}{@{}lccc@{}}
\toprule
\textbf{Scale (Negative / Positive Pole)} & \textbf{$M$} & \textbf{SD} & \textbf{$t(83)$} \\
\midrule
Obstructive / supportive & $+1.05$ & 1.12 & $8.59^{*}$ \\
Complicated / easy & $+0.71$ & 1.27 & $5.17^{*}$ \\
Inefficient / efficient & $+1.01$ & 1.17 & $7.95^{*}$ \\
Confusing / clear & $+1.17$ & 1.24 & $8.62^{*}$ \\
Boring / exciting & $+0.86$ & 1.30 & $6.04^{*}$ \\
Not interesting / interesting & $+0.85$ & 1.22 & $6.36^{*}$ \\
Conventional / inventive & $+0.89$ & 1.26 & $6.49^{*}$ \\
Usual / leading edge & $+1.27$ & 1.15 & $10.11^{*}$ \\
\midrule
\textbf{Pragmatic ($\alpha = 0.911$)} & $\mathbf{+0.99}$ & \textbf{1.07} & $\mathbf{8.48^{*}}$ \\
\textbf{Hedonic ($\alpha = 0.896$)} & $\mathbf{+0.97}$ & \textbf{1.08} & $\mathbf{8.23^{*}}$ \\
\textbf{Overall UX ($\alpha = 0.928$)} & $\mathbf{+0.98}$ & \textbf{0.99} & $\mathbf{9.01^{*}}$ \\
\bottomrule
\multicolumn{4}{@{}l}{\scriptsize $^{*}$All one-sample $t$-tests against midpoint $0$ are significant at $p < .001$.}
\end{tabular}
\label{tab2}
\end{center}
\end{table}

\begin{figure}[htbp]
\centering
\includegraphics[height=16.0cm]{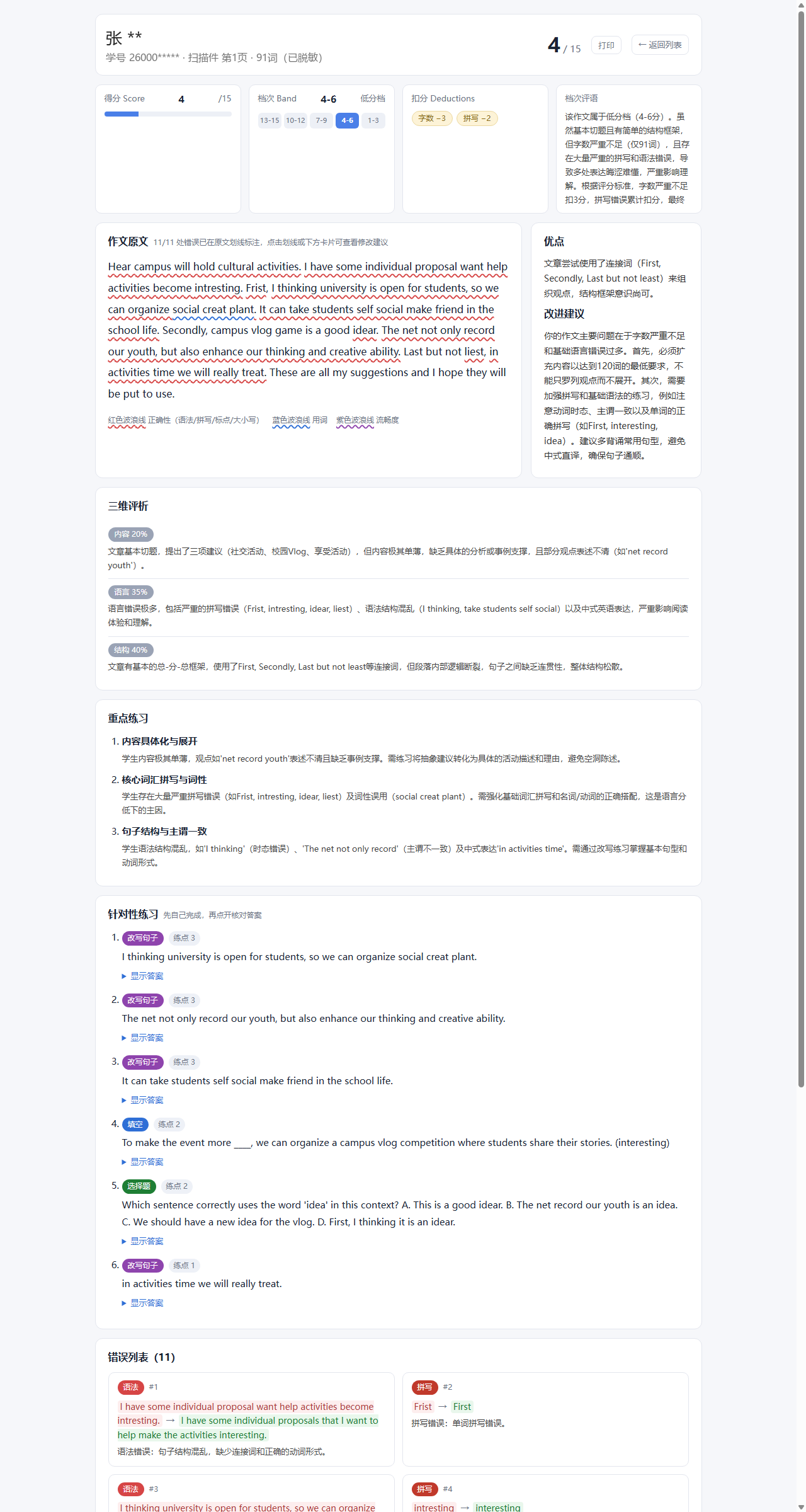}
\caption{Anonymized view of a student's interactive HTML feedback report
showing CET score bars and inline color-coded error underlines linked to
bilingual correction cards.}
\label{fig5}
\end{figure}
Students rated all six features positively ($M = 3.80$--$4.00$), with high
internal consistency ($\alpha = 0.936$ for F1--F6 and $\alpha = 0.947$
overall). Every item exceeded the midpoint of 3.0
($p < .001$; see Table~\ref{tab:feat}). In a multi-select prompt asking students to select their most useful features (targeting three choices), strengths-and-advice
commentary ranked first (49 selections, 58.3\%), followed by correction cards
with Chinese notes (48, 57.1\%), inline underlines (46, 54.8\%),
prioritized practice directions (45, 53.6\%), CET scoring (40, 47.6\%), and
exercises (33, 39.3\%). Effectiveness ratings were positive but more moderate:
56.0\% agreed that the system met their learning needs (EFF1), and 66.7\%
reported improved revision efficiency and outcomes (EFF2).

\begin{table}[htbp]
\caption{Feature Usefulness and Effectiveness ($N = 84$; 5-Point Scale)}
\begin{center}
\footnotesize
\setlength{\tabcolsep}{4pt}
\begin{tabular}{@{}llccc@{}}
\toprule
\textbf{Code} & \textbf{Feature / Item (Abridged)} & \textbf{$M$} & \textbf{SD} & \textbf{Top-2 (\%)} \\
\midrule
F1 & Inline color-coded error underlines & 3.80 & 0.90 & 63.1 \\
F2 & Correction cards w/ Chinese notes & 3.99 & 0.75 & 76.2 \\
F3 & CET band and dimension scoring & 3.94 & 0.83 & 71.4 \\
F4 & Strengths and improvement advice & 3.98 & 0.74 & 73.8 \\
F5 & Three prioritized practice points & 4.00 & 0.74 & 75.0 \\
F6 & Exercises from one's own errors & 3.95 & 0.77 & 70.2 \\
\midrule
EFF1 & Meets my writing-learning needs & 3.76 & 0.91 & 56.0 \\
EFF2 & Loop improved revision efficiency & 3.83 & 0.82 & 66.7 \\
\bottomrule
\multicolumn{5}{@{}l}{\scriptsize Note: Top-2 = ratings $\ge 4$; all items exceed midpoint $3.0$ at $p < .001$.}
\end{tabular}
\label{tab:feat}
\end{center}
\end{table}

\subsection{Qualitative Themes}

Thematic analysis of Q1--Q5 surfaced three core themes regarding the interactive
report (Fig.~\ref{fig5}): (1)~\emph{Immediacy and diagnostic clarity}: students
praised inline highlights paired with Chinese explanations and transition
examples (e.g., \emph{``the feedback page highlighted where my paragraph
transitions were unnatural\dots I realized the logical chain between paragraphs
was broken''}); (2)~\emph{Transcription edge cases and mobile friction}:
distrust centered on crossed-out words or illegible script being misread,
alongside dense mobile layouts, lost exercise inputs on page exit, and no
built-in error-reporting button; and (3)~\emph{Trust in local privacy and
governance}: reactions to local processing plus code/teacher verification were positive (\emph{``processing locally without uploading to the
cloud feels much safer\dots with code checks and teacher review, I trust the
grading results even more''}), with improvement requests centering on one-click
misread reporting, a semester mistake notebook, and model essays.

\subsection{Implications and Limitations}

Beyond course-level deployment metrics, our findings point to three design
principles for generative-AI writing assessment. First, \emph{analog anchoring}
safeguards authorship validity by retaining timed, paper-based composition
aligned with CET-4 rubrics. Second, \emph{on-premises inference} on a single 16~GB
consumer GPU demonstrates operational viability at course scale, extending
open-source grading evidence \cite{b23} to handwritten EFL writing
while upholding institutional data sovereignty \cite{b13}. Third,
\emph{deterministic guardrails} are indispensable: without code verification
and roster reconciliation, over one quarter of records would expose
hallucinated quotes or identity mismatches (Table~\ref{tab:guard}), directly
addressing prior LLM reliability concerns \cite{b21}. Together, these
principles form a transferable ``AI proposes, code verifies, teacher
arbitrates'' governance model for high-stakes educational AI. Even so, the
modest SUS score (60.39) shows that reliable pipelines still require smoother
learner onboarding and mobile-responsive layout. Finally, as a single-institution
practice report, this study does not yet establish controlled longitudinal writing gains or the
pedagogical accuracy of every verified correction, all of which remain
priorities for future evaluation.

\section{Conclusion}

This paper presented an on-premises writing-feedback system that integrates
supervised handwritten assessment, local open-weight models, deterministic
verification, and teacher arbitration. Its semester-long deployment demonstrated
that private, timely feedback is operationally feasible at course scale.
Students reported positive user experience and favorable perceptions of the
feedback features, while also identifying difficulties with initial onboarding,
mobile use, and reporting transcription errors. Future research may evaluate  the pedagogical quality of generated corrections and longitudinal writing outcomes.

\section*{Acknowledgment}

The author sincerely thanks the students who participated in the deployment and
completed the evaluation questionnaire.

\end{document}